\documentclass[conference]{IEEEtran}
\usepackage{times}
\usepackage[numbers]{natbib}
\usepackage{amsmath,amssymb,amsfonts}
\usepackage{graphicx,booktabs,array}
\usepackage{tikz}
\usepackage{xspace}
\usetikzlibrary{arrows.meta,positioning,shapes.geometric}
\usepackage[bookmarks=true,hidelinks]{hyperref}

\newcommand{\secref}[1]{Section~\ref{#1}}
\renewcommand{\eqref}[1]{Eqn~\ref{#1}}
\newcommand{\figref}[1]{Figure~\ref{#1}}

\newcommand{\tabref}[1]{Table~\ref{#1}}

\newcommand{\eqnref}[1]{\eqref{#1}}

\newcommand{\todo}[1]{\textcolor{red}{TODO: #1}}

\def\method{CORES\xspace}
\def\piofive{$\pi_{0.5}$}

\def\weblink{\urllink[pre = \bgroup\bf, post = \egroup]}

  {\begin{mdframed}[topline=false, bottomline=false, rightline=false,%
    linewidth=1pt,linecolor=black,%
    leftmargin=1cm,rightmargin=1cm,%
    innerleftmargin=10pt,innerrightmargin=10pt,%
    innertopmargin=0pt,innerbottommargin=0pt,%
    skipabove=\baselineskip,skipbelow=\baselineskip]%
   \fontfamily{ppl}\selectfont
  }%
  {\end{mdframed}}

\def\qone{\textbf{Q1}}
\def\qtwo{\textbf{Q2}}
\def\qthree{\textbf{Q3}}

\newcommand{\para}[1]{\par\noindent\textbf{#1.}\enspace\ignorespaces}

\newif\ifshort
\shorttrue

\newif\ifarxiv
\arxivtrue

\usepackage{capt-of}
\newif\ifteaser
\teasertrue
\definecolor{tInk}{HTML}{262A30}
\definecolor{tRef}{HTML}{4B5B70}
\definecolor{tEmb}{HTML}{D9822B}
\definecolor{tEmbL}{HTML}{F6DCC0}
\definecolor{tEmbD}{HTML}{B5651A}
\definecolor{tTest}{HTML}{1F8A7A}
\definecolor{tGrey}{HTML}{8C99A6}
\definecolor{tGreyL}{HTML}{EEF1F4}
\newcommand{\teasersurfacewidth}{4.40}
\newcommand{\teaserpoint}[3]{\path (surf.south west) ++({(1-#2)*\teasersurfacewidth},#3*\teasersurfacewidth*\teasersurfaceaspect) coordinate (#1);}
\newcommand{\teaserrobot}[7]{%
  \node[inner sep=0pt, anchor=south west, draw=#5, line width=.8pt] (f) at (#1,#2) {\includegraphics[width=1.07cm,height=0.764cm]{figure/teaser/#3}};
  \if\relax\detokenize{#4}\relax\else\node[font=\tiny, text=tInk, fill=white, fill opacity=.85, text opacity=1, inner xsep=1.2pt, inner ysep=1pt, anchor=north west] at ([shift={(.02,-.02)}]f.north west) {\vphantom{Kg}#4};\fi
  \draw[#5, line width=.5pt] (f.#7) -- (#6);
  \draw[#5, line width=.8pt, fill=white, fill opacity=.3] (#6) circle (2.2pt);}

\begin{document}
\title{Scaling Embodiments for Robot Manipulation}

\vspace{5pt} 
\author{Bo Ai$^{1*}$, Shresth Grover$^{2*}$, Darin Djapri$^{1}$, Etienne Casanova$^{1}$, Marcel Torne$^{1}$, Yixuan Huang$^{2}$, \\ Jiankai Sun$^{1}$, Tom Silver$^{2}$, Anirudha Majumdar$^{2}$, Dhruv Shah$^{2}$, Chelsea Finn$^{1}$   
\vspace{5pt} \\
\authorblockA{$^{1}$Stanford University \quad $^{2}$Princeton University \quad $^{*}$Equal contribution} 
\authorblockA{\textbf{\textcolor{magenta}{\url{https://www.albertboai.com/embodiment-scaling}}}}  \\
}

\ifteaser
  \makeatletter
  \let\titleblock\@maketitle
  \renewcommand{\@maketitle}{\titleblock\vspace{-0.6em}%
\begin{center}
\begin{tikzpicture}[font=\scriptsize, text=tInk,
  thead/.style={font=\footnotesize\bfseries, inner sep=0pt, anchor=base},
  tsub/.style={font=\scriptsize, inner sep=0pt, anchor=base},
  ttiny/.style={font=\tiny, inner sep=0pt, text=tInk},
  tax/.style={draw=tInk, line width=.45pt}]
  \node[inner sep=0pt, anchor=south west] (surf) at (1.15,1.14) {\reflectbox{\includegraphics[width=\teasersurfacewidth cm]{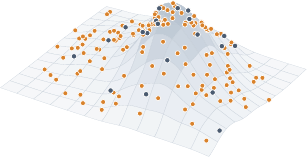}}};
  \def\teasersurfaceaspect{0.5122}
\teaserpoint{realpanda}{0.7316}{0.7706}
\teaserpoint{realure}{0.6447}{0.7799}
\teaserpoint{realiiwa}{0.7668}{0.7078}
\teaserpoint{realsawyer}{0.7238}{0.7060}
\teaserpoint{testgen}{0.5459}{0.6162}
\teaserpoint{testxarm}{0.6140}{0.9329}
\teaserpoint{testfranka}{0.6179}{0.8791}
\teaserpoint{testyam}{0.5798}{0.9479}
\teaserpoint{gend}{0.4574}{0.5213}
\teaserpoint{genc}{0.2764}{0.5711}
\teaserpoint{gena}{0.5424}{0.9382}
\teaserpoint{genb}{0.5411}{0.7429}

  \node[thead] at (2.90,4.80) {Embodiment space};
  \node[font=\scriptsize\bfseries, text=tRef, align=left, anchor=west, inner sep=0pt] at (0,4.12) {Real robots\\(50)};
  \node[font=\scriptsize\bfseries, text=tEmb, align=left, anchor=west, inner sep=0pt] at (0,0.40) {Generated\\robots (86K)};
  \teaserrobot{1.40}{3.72}{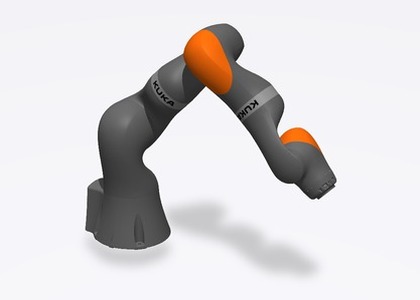}{iiwa}{tRef}{realiiwa}{south}
  \teaserrobot{2.52}{3.72}{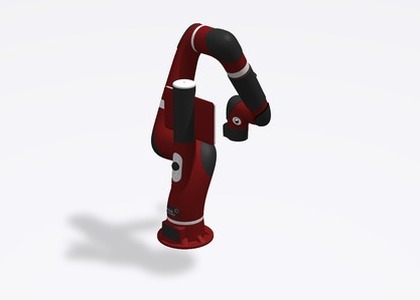}{Sawyer}{tRef}{realsawyer}{south}
  \teaserrobot{3.64}{3.72}{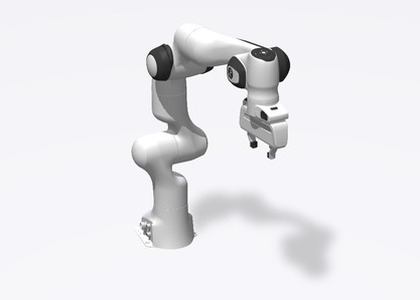}{Franka}{tRef}{realpanda}{south}
  \teaserrobot{4.76}{3.72}{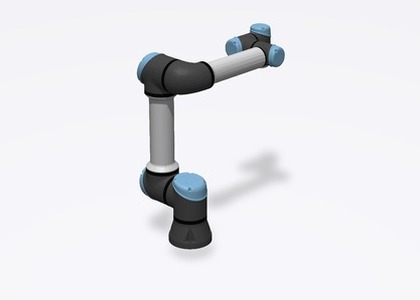}{UR5e}{tRef}{realure}{south}
  \teaserrobot{1.40}{0}{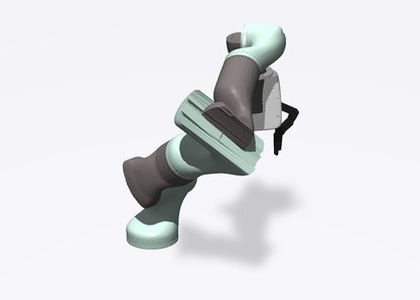}{}{tEmb}{gena}{north}
  \teaserrobot{2.52}{0}{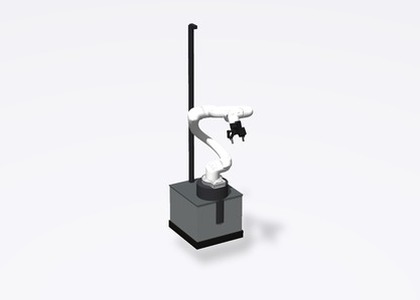}{}{tEmb}{genb}{north}
  \teaserrobot{3.64}{0}{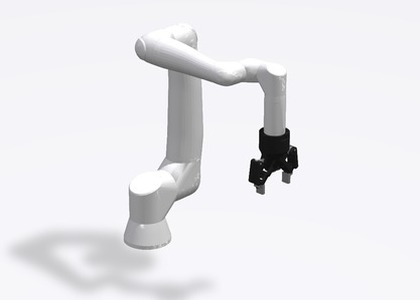}{}{tEmb}{gend}{north}
  \teaserrobot{4.76}{0}{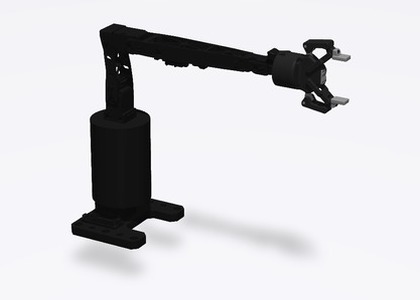}{}{tEmb}{genc}{north}
  \foreach \p in {testgen, testxarm, testyam} {\draw[tTest, line width=1pt] (\p) circle (2.8pt);}
  \node[thead] at (7.25,4.80) {Training data};
  \node[inner sep=0pt, anchor=north] (preal) at (7.25,4.52) {\includegraphics[width=2.30cm]{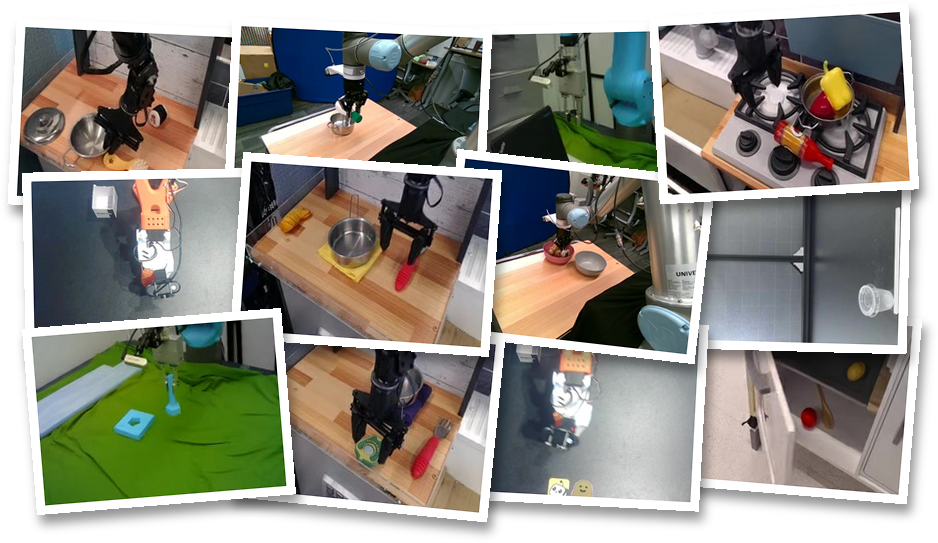}};
  \node[tsub, text=tRef] at (7.25,2.95) {Real-robot data (79K)};
  \node[inner sep=0pt, anchor=south] (psim) at (7.25,0) {\includegraphics[width=2.30cm]{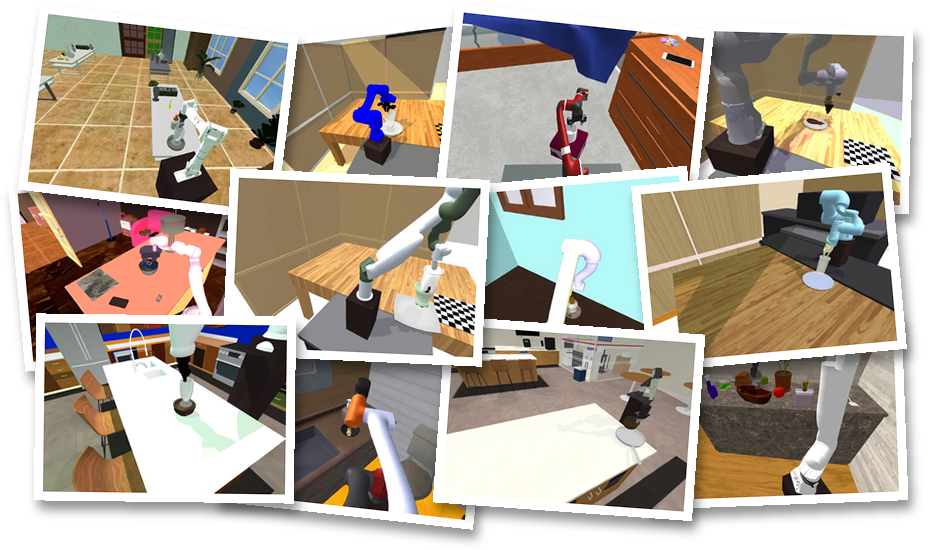}};
  \node[tsub, text=tEmb] at (7.25,1.45) {Simulation data (1.4M)};
  \draw[tRef, line width=.6pt, -{Stealth[length=2.8pt]}] (5.87,4.12) -- (6.09,4.12);
  \draw[tEmb, line width=.6pt, -{Stealth[length=2.8pt]}] (5.87,0.40) -- (6.09,0.40);
  \shade[left color=white, right color=tEmbL] (8.62,0) -- (8.95,1.16) -- (8.95,3.36) -- (8.62,4.52) -- cycle;
  \shade[left color=tEmbL, right color=white] (10.00,1.16) -- (10.40,0) -- (10.40,4.52) -- (10.00,3.36) -- cycle;
  \fill[tEmb, rounded corners=4pt] (8.95,1.16) rectangle (10.00,3.36);
  \node[font=\footnotesize\bfseries, text=white, inner sep=0pt] at (9.475,2.26) {Policy};
  \node[thead] at (9.475,4.80) {\method{}};
  \draw[tInk, line width=.6pt, -{Stealth[length=3.5pt]}] (5.74,2.14) -- (8.93,2.14);
  \fill[white] (6.63,2.01) rectangle (7.87,2.27);
  \begin{scope}
    \clip[rounded corners=2.2pt] (6.65,2.03) rectangle (7.85,2.25);
    \foreach \k/\t in {0/85, 1/30, 2/60, 3/100, 4/20, 5/70, 6/45, 7/90} {\fill[tEmb!\t] (6.65+.15*\k,2.03) rectangle ++(.15,.22);}
    \foreach \k in {1,...,7} {\draw[white, line width=.7pt] (6.65+.15*\k,2.03) -- ++(0,.22);}
  \end{scope}
  \node[tsub, font=\scriptsize\bfseries] at (7.25,2.39) {Embodiment token};
  \node[thead, text=tTest] at (14.125,4.80) {\tikz[baseline=-.6ex]\draw[tTest, line width=1.1pt] circle (2.4pt);\ Unseen robots in the real world};
  \foreach \cx/\name/\img in {10.55/TidyBot++ Kinova/real_kinova, 12.9667/TidyBot++ xArm7/real_xarm, 15.3833/YAM/real_yam} {
    \node[inner sep=0pt, anchor=south west] at (\cx,2.83) {\includegraphics[width=2.3167cm,height=1.47cm]{figure/teaser/\img_1.jpg}};
    \node[inner sep=0pt, anchor=south west] at (\cx,1.30) {\includegraphics[width=2.3167cm,height=1.47cm]{figure/teaser/\img_2.jpg}};
    \draw[tTest, line width=.8pt] (\cx,1.30) rectangle ++(2.3167,3.00);
    \node[tsub, font=\scriptsize] at (\cx+1.1583,4.40) {\name};}
  \foreach \x/\y/\len/\name/\v/\c/\w in {10.55/.84/3.525/{\method{}}/71/tEmb/\bfseries, 14.175/.84/3.525/{Agentic method (RAX)}/28/tGrey/\mdseries, 10.55/.28/2.3167/{LAP}/9/tGrey/\mdseries, 12.9667/.28/2.3167/{OmniAct}/3/tGrey/\mdseries, 15.3833/.28/2.3167/{$\pi_{0.5}$}/0/tGrey/\mdseries} {
    \node[tsub, font=\scriptsize\w, anchor=base west] at (\x,\y) {\name};
    \node[tsub, font=\scriptsize\w, anchor=base east] at (\x+\len,\y) {\v\%};
    \fill[tGreyL] (\x,\y-.20) rectangle ++(\len,.08);
    \fill[\c] (\x,\y-.20) rectangle ++({\len*\v/100},.08);}
\end{tikzpicture}
\setcounter{figure}{0}

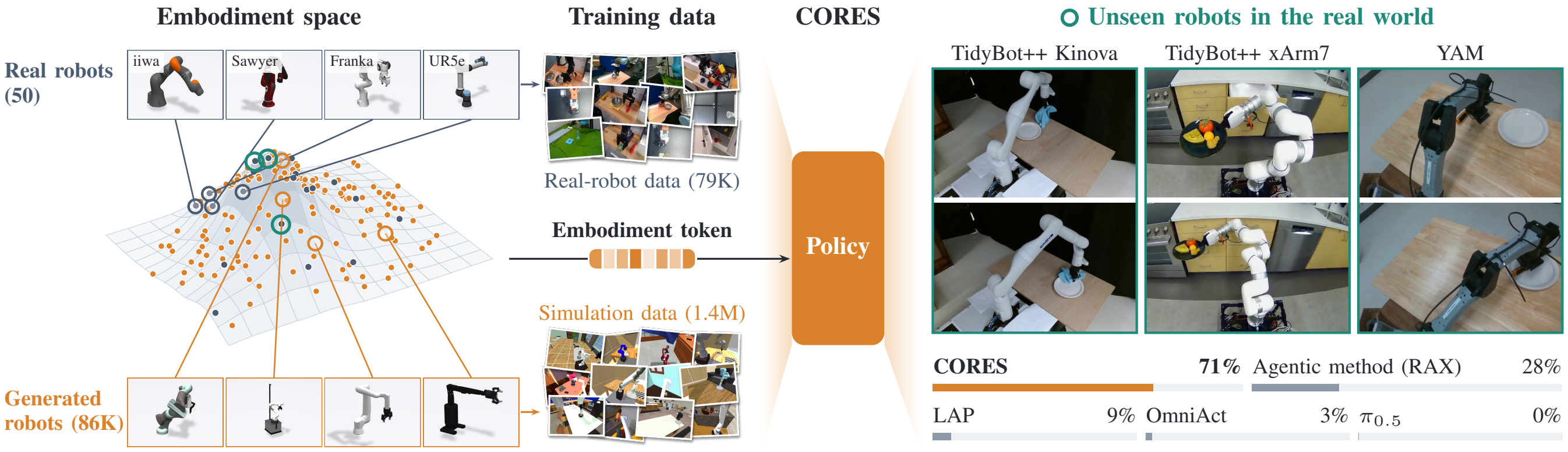
\captionof{figure}{\textbf{One policy across the embodiment space.} The surface illustrates a distribution over the high-dimensional embodiment space, where each point is a robot embodiment. Fitting this distribution to commonly used robot arms, which sparsely cover the space, enables dense sampling for simulated data collection. Conditioned on an embodiment token and co-trained on these simulated demonstrations with public real-robot data, \method{} transfers zero-shot to diverse unseen robots in simulation and the real world, substantially outperforming baselines.}
\label{fig:teaser}
\end{center}\vspace{-1.4em}}
  \makeatother
\fi
\maketitle

\begin{abstract}
Robot foundation models underpin the vision of controlling any robot to perform any task, but existing robot datasets cover only a sparse set of embodiments, fundamentally limiting the breadth of cross-embodiment transfer. We introduce a training recipe that enables a single policy to control robots that differ in sensing, kinematics, dynamics, actuation, and control interfaces, seen or unseen during training. 
The core idea is to leverage simulation to generate demonstrations from many embodiment variations at scale, and to encode each embodiment as a token that conditions the policy, so that it learns control signals as an explicit function of the embodiment. Trained on public robot datasets and 1.4 million demonstrations across 86,000 generated embodiments from simulation, our policy, \method{}, transfers zero-shot to embodiments absent from its training data, including two TidyBots with xArm and Kinova arms, respectively, and a static YAM. These results establish large-scale embodiment variation and explicit embodiment conditioning as a feasible route to generalist policies that broadly transfer across robot embodiments.
\end{abstract}

\setlength{\abovedisplayskip}{4pt}
\setlength{\belowdisplayskip}{4pt}
\setlength{\abovedisplayshortskip}{2pt}
\setlength{\belowdisplayshortskip}{2pt}

\IEEEpeerreviewmaketitle

\ifshort
  \section{Introduction}

\input{figure/method}


Robot foundation models aim to control any robot on any task. A key step towards this goal is zero-shot cross-embodiment transfer, the ability to control a robot absent from training despite differences in sensing, kinematics, dynamics, actuation, and control interfaces. Such transfer would allow one policy to operate different robots as they wear or are redesigned~\cite{ai2026intelligence}. Despite recent progress~\cite{wang2026kite,piseno2026cloak,physicalintelligence2026pi07}, zero-shot transfer to a wide range of embodiments without target-specific data remains out of reach. We ask whether a single manipulation policy can control robots for which it has no data and what training recipe makes this possible.

A fundamental bottleneck is embodiment coverage. Robot embodiments span a high-dimensional space, yet the largest real-world manipulation datasets cover only a few dozen sparse points~\cite{oneill2024open,khazatsky2024droid,walke2023bridgedata,punamiya2026egoverse}. Prior work addresses this scarcity by leveraging 
embodiment-invariant representations, such as contact~\cite{wang2026kite, piseno2026cloak}, language semantics~\cite{zha2026lap, zha2026egolap}, and motion flow~\cite{he2025scaling, li2026egowam} for model training. These inductive biases help reduce the embodiment gap, but they encode assumptions about the information needed for task completion. Another idea is to directly learn action prediction from multi-embodiment data~\cite{physicalintelligence2026pi07, Doshi2024crossformer, Yang2024Pushing}. Yet such sparse support leaves the mapping from embodiment to control underspecified, so policies can fit individual training robots without learning how control varies across the underlying space. We directly address this bottleneck by scaling embodiment coverage in data.



Our key insight is that simulation offers a practical path to scaling up embodiments for data collection. While building diverse physical hardware is prohibitively costly, simulation enables systematic generation and variation of embodiment parameters and large-scale data collection. The key to such generation is to construct an embodiment distribution that is both broad for learning and faithful to real-world variations, which we statistically estimate with real-world robot models. 

Training a policy on a large number of embodiments raises a second, fundamental question for model design: how should we represent embodiments to inform control? When datasets span a small number of visually distinct robots, inferring embodiment from visual observations can appear sufficient~\cite{physicalintelligence2026pi07,deshpande2026molmob0t}. At scale, however, images alone become ambiguous whenever visually similar robots differ in dynamics, actuation, or control. A principled solution is to provide these physical parameters explicitly as input~\cite{bohlinger2025one, patel2024getzero, ha2026transformer}, enabling the policy to learn control as a function of embodiment, but this mechanism remains largely unexplored in vision-based manipulation at large embodiment scale due to lack of data.


Overall, \textbf{we hypothesize that scaling embodiment coverage in simulation during training, combined with explicit embodiment conditioning, can enable a single policy to transfer zero-shot to diverse embodiments}.
To test this hypothesis, we introduce \method{} (Cross-embOdiment generalization via Robot Embodiment Scaling), a single policy trained on 1.4 million simulated demonstrations from $\sim$86,000 generated embodiments alongside public robot datasets (\figref{fig:method}). In simulation, \method{} controls diverse seen and unseen robots, with performance scaling as the number of training embodiments increases. In the real world, \method{} performs manipulation tasks on robots for which no simulation or real-world data was collected: two TidyBots equipped with an xArm and a Kinova arm, and a YAM arm (\figref{fig:teaser}). 
These results support our hypothesis, demonstrating that scaling embodiment variation with explicit physical conditioning offers a promising path toward broad cross-embodiment transfer.

  \section{Related Work}
\ifarxiv
\begin{figure*}[t]
\centering
\includegraphics[width=\textwidth]{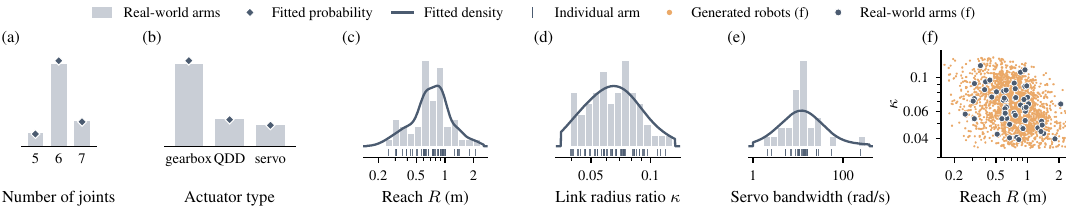}
\caption{\textbf{Fitting real-world embodiment distribution.} (a,~b)~Two example discrete design variables. Bars show their frequencies among the 50 real-world arms and diamonds show the fitted categorical probabilities. (c--e)~Three example continuous design variables on logarithmic axes. Bars show the real-world arms, ticks mark individual arms, and the curve is the fitted kernel density, which is smooth and therefore interpolates and extrapolates from the sparse real-world designs. (f)~Reach and link radius of 2{,}000 generated robots, sampled jointly through the Gaussian copula. Our estimated embodiment distribution allows us to generate a wide range of embodiments that are faithful to real-world designs. }
\label{fig:emb-fit}
\end{figure*}
\fi

\para{Cross-embodiment manipulation}
Real-world manipulation datasets cover only a few dozen embodiments~\cite{oneill2024open,khazatsky2024droid,walke2023bridgedata,punamiya2026egoverse}. 
Prior work mitigates this scarcity either by abstracting away the robot through embodiment-agnostic representations, such as contact~\cite{wang2026kite,piseno2026cloak}, language actions~\cite{zha2026lap,zha2026egolap}, and motion flow~\cite{he2025scaling,li2026egowam}, or by converting data across robots via explicit visual correspondence~\cite{lepert2025masquerade,lepert2025phantomtrainingrobots,hu2021know}.
Other methods directly train joint or end-effector policies on cross-embodiment datasets~\cite{physicalintelligence2026pi07, Doshi2024crossformer, Yang2024Pushing}, which remain bottlenecked by dataset breadth. We address the fundamental bottleneck of sparse embodiment coverage by generating embodiments and data in simulation at scale.



\para{Scaling embodiments in simulation}
Large-scale cross-embodiment training in simulation has enabled policies to transfer to novel robots in navigation~\cite{eftekhar2026ring}, locomotion~\cite{bohlinger2025one,ai2025scaling}, and dexterous manipulation from state or depth observations~\cite{patel2024getzero,he2025scaling}. 
For vision-based manipulation, by contrast, prior work has primarily used simulation to vary tasks and scenes~\cite{nasiriany2024robocasa,nasiriany2026robocasa365,maddukuri2025sim}, with at most a handful of robots~\cite{mandlekar2023mimicgen,chen2025robotwin,deshpande2026molmob0t}. The primary challenges of bringing embodiment scaling to manipulation are (i) generating embodiments that are diverse enough for learning yet reflect realistic robot designs, and (ii) transferring the learned policy from simulation to the real world. This work tackles the first by proposing a two-stage embodiment generation pipeline that fits the statistical dependence among design variables to real robots and derives the remaining parameters physically, so that geometry, actuation, and control stay mutually consistent, and the second by initializing from pretrained models with broad priors~\cite{black2025pi05, deshpande2026molmob0t} and co-training with real-world data~\cite{maddukuri2025sim}. Concurrent work, OmniAct~\cite{fan2026omniact}, generates arms procedurally, but samples design parameters from manually specified ranges rather than grounding them to real robots.


\para{Embodiment conditioning}
Most VLAs infer embodiment implicitly from observations~\cite{physicalintelligence2026pi07,deshpande2026molmob0t}, which fails under perceptual ambiguity, or rely on per-robot projectors~\cite{bjorck2025groot} and source embeddings~\cite{zheng2025xvla} that cannot generalize zero-shot to novel embodiments. Conversely, explicit parameter conditioning enables zero-shot transfer in state-based locomotion~\cite{chen2018hardware,bohlinger2025one}, in-hand manipulation~\cite{patel2024getzero}, and trajectory tracking for arms~\cite{ha2026transformer}, while in-context adaptation handles novel morphologies in locomotion~\cite{liu2025locoformer} and unseen controller gains in manipulation~\cite{yang2026crosscontroller}. Recent VLAs explore explicit embodiment conditioning~\cite{suzuki2026embedding,li2026aceego,lin2026holobrain}, but only across limited variations at small scale without zero-shot transfer. Concurrent work OmniAct~\cite{fan2026omniact} conditions on a kinematic graph expressed in the frame of each observing camera, which requires calibrated extrinsics, and it omits dynamics and control parameters. 
In this work, we seek to scale general, explicit embodiment conditioning in simulation to achieve broad zero-shot cross-embodiment transfer. 

\fi

\section{Methodology}
\label{sec:methodology}
\ifarxiv\else
\begin{figure*}[t]
\centering
\includegraphics[width=\textwidth]{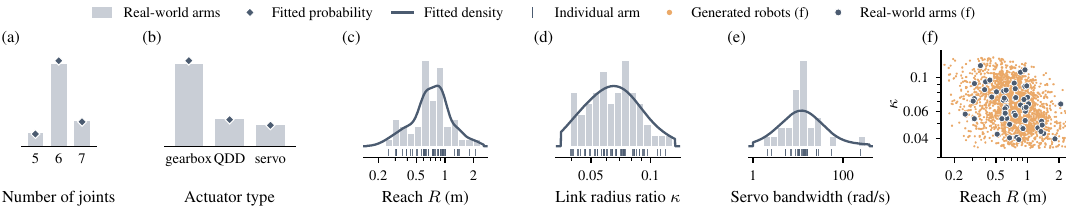}
\caption{\textbf{Fitting real-world embodiment distribution.} (a,~b)~Two example discrete design variables. Bars show their frequencies among the 50 real-world arms and diamonds show the fitted categorical probabilities. (c--e)~Three example continuous design variables on logarithmic axes. Bars show the real-world arms, ticks mark individual arms, and the curve is the fitted kernel density, which is smooth and therefore interpolates and extrapolates from the sparse real-world designs. (f)~Reach and link radius of 2{,}000 generated robots, sampled jointly through the Gaussian copula. Our estimated embodiment distribution allows us to generate a wide range of embodiments that are faithful to real-world designs. }
\label{fig:emb-fit}
\end{figure*}
\fi

We seek a single policy that controls a wide range of seen and unseen rigid-body manipulators. The key idea is to train on large-scale, physically consistent variations in simulation alongside explicit embodiment conditioning, allowing the policy to capture how control varies across the underlying design space. 
We detail key components below. 

\subsection{Embodiment Generation}
\label{sec:emb-generation}


\para{Overview}
We focus on rigid, fully actuated serial arms with five to seven revolute joints and a gripper, on a fixed or holonomic mobile base, the class that covers the arms most widely used in robot learning. Such a robot is specified by hundreds of parameters, which are strongly coupled in real designs. For instance, for the same payload, a longer arm needs stronger actuators, stronger actuators tend to be heavier, and an arm with greater inertia needs higher feedback gains to respond equally fast. Sampling these parameters independently therefore yields physically inconsistent robots. Estimating their joint distribution is not feasible either, since only a few dozen real arms are available. 
To tackle this, we factor generation into two stages (\figref{fig:method}a). We first sample a small set of design variables, which comprise a tuple $d$ of discrete choices, such as the joint layout and the gripper model, and a vector $\xi$ of continuous quantities, such as the reach and the structural density. A deterministic construction $g$ then derives from them the full specification $x$ of the robot, that is, all kinematic, inertial, actuation, and control parameters of its simulation model. Generation therefore takes the form
\begin{equation}
x = g(d,\xi), \qquad (d,\xi)\sim p(d)\,p(\xi\mid d).
\label{eq:generation}
\end{equation}
We estimate only $p(d)\,p(\xi\mid d)$ from data, whereas $g$ derives masses, inertias, torque limits, and controller gains, which keeps them mutually consistent by construction. We list the design variables in the following paragraphs.

\para{Robot collection}
We build the statistical model from a collection of 50 real robot arms, chosen to represent the arms used in robot learning today. To this end, we rank arms by how widely the community uses them, which we measure by their share of public real-robot datasets~\cite{oneill2024open,khazatsky2024droid,walke2023bridgedata}, their use in generalist policies~\cite{octomodelteam2024octo,kim2024openvla,black2024pi0}, and the availability of open simulation models~\cite{menagerie, robot_descriptions}, and keep the 50 highest-ranked arms with five to seven revolute joints.
For each arm, we compile its kinematic and inertial model, vendor specifications, and controller parameters, together with the grippers, bases, and control rates during deployment. We estimate the distribution $p(d)\,p(\xi\mid d)$ (\eqnref{eq:generation}) from this collection. 

\para{Parameter sampling}
The discrete variables are the joint layout, which fixes the number of joints and the arrangement of their axes, the gripper model, the control frequency, and the base, either a fixed mount or a holonomic mobile base modeled after TidyBot++~\cite{wu2024tidybot}.
Each discrete variable follows a categorical distribution whose probabilities are the frequencies observed in the robot collection (\figref{fig:emb-fit}). The continuous variables describe the camera extrinsics, link geometry, mass distribution, actuation, and servo response of the robot. Each continuous variable follows a kernel density estimate fitted across the robot collection (\figref{fig:emb-fit}c--e). We sample correlated variables jointly through a Gaussian copula, which retains the fitted marginals while reproducing the dependence observed across real arms. 
Let $F_j$ denote the cumulative distribution function of the fitted marginal of variable $j$, $\Phi$ the standard normal cumulative distribution function, and $\Sigma$ the correlation matrix estimated from the collection. We then obtain each variable $\xi_j$ from a correlated Gaussian sample $z$ as
\begin{equation}
z\sim\mathcal{N}(0,\Sigma), \qquad \xi_j = F_j^{-1}\big(\Phi(z_j)\big).
\label{eq:copula}
\end{equation}

\para{Physical derivation}
The construction $g$ follows the dependencies of robot design, progressing from geometry to mass, actuation, and control. We first scale the link dimensions to the sampled reach and proportions, then compute the mass and inertia of the links, gripper, and base from their geometry and density. Next, we size each joint's peak torque with its torque margin to cover the worst-case gravitational and inertial loads of the distal links, actuators, and gripper across sampled configurations. As heavier actuators increase the load on proximal joints, we iterate this sizing to a fixed point. Finally, we set controller gains for each joint and mobile-base axis to achieve the sampled bandwidth and damping ratio for the inertia it drives, and reject any embodiment whose target response is unachievable.


\input{figure/robot-views}
\providecommand{\figfont}{\rmfamily}
\definecolor{expink}{HTML}{262A30}
\definecolor{expoursA}{HTML}{D9822B}
\definecolor{expoursB}{HTML}{E9AC6E}
\definecolor{expoursC}{HTML}{F5D2B0}
\definecolor{expbaseA}{HTML}{5F6B77}
\definecolor{expbaseB}{HTML}{9AA4AE}
\definecolor{expbaseC}{HTML}{D3D9DF}
\definecolor{expwash}{HTML}{F1F3F5}
\definecolor{expgrid}{HTML}{C9D0D6}
\def\expy{.024}
\tikzset{expplot/.style={x=1cm,y=1cm,font=\figfont\scriptsize,text=expink,line cap=butt},
  expax/.style={draw=expink,line width=.5pt},
  explabel/.style={font=\figfont\scriptsize,inner sep=1pt,text=expink},
  exppanel/.style={font=\figfont\scriptsize,inner sep=0pt,anchor=base west,text=black}}
\newcommand{\expyaxis}[1][1]{%
  \draw[expax] (0,0)--(0,{100*\expy});
  \foreach \v in {0,25,50,75,100}{
    \draw[expax] (0,{\v*\expy})--(-.06,{\v*\expy});
    \node[explabel,anchor=east] at (-.09,{\v*\expy}) {\v};}
  \ifnum#1=1 \node[explabel,rotate=90,anchor=south] at (-.50,{50*\expy}) {Success rate (\%)};\fi}
\newcommand{\expxaxis}[1]{\draw[expax] (0,0)--(#1,0);}
\newif\ifexperr \experrfalse
\newcommand{\experr}[4]{%
  \ifexperr
  \pgfmathsetmacro{\exph}{1.96*sqrt(#2*(100-#2)/#3)}%
  \pgfmathsetmacro{\expup}{min(100,#2+\exph)}%
  \pgfmathsetmacro{\explo}{max(0,#2-\exph)}%
  \draw[#4,line width=.4pt] ({#1},{\explo*\expy})--({#1},{\expup*\expy})
    ({#1-.04},{\expup*\expy})--({#1+.04},{\expup*\expy})
    ({#1-.04},{\explo*\expy})--({#1+.04},{\explo*\expy});\fi}
\newcommand{\expbar}[5]{%
  \fill[#5] ({#1},0) rectangle ({#1+#2},{#3*\expy});
  \ifexperr\else\node[explabel,anchor=south,inner sep=.6pt] at ({#1+.5*#2},{#3*\expy+.01}) {#3};\fi
  \experr{#1+.5*#2}{#3}{#4}{expink}}
\newcommand{\expswatch}[2]{\fill[#1] (0,-.055) rectangle (.18,.055);
  \node[explabel,anchor=west] at (.22,0) {#2};}
\newcommand{\expwatermark}[2]{\node[rotate=11,text=expink!45,fill=white,fill opacity=.75,text opacity=1,
  inner sep=1.2pt,font=\figfont\scriptsize\bfseries] at (#1,#2) {PLACEHOLDER};}
\newcommand{\expfinray}[2]{%
  \def\expfw{.30}%
  \fill[white] (0,0)--(0,-#1) .. controls (.5*\expfw,-.55*#1) and (.95*\expfw,-.28*#1) .. (\expfw,0)--cycle;
  \begin{scope}
    \clip (0,0)--(0,-#1) .. controls (.5*\expfw,-.55*#1) and (.95*\expfw,-.28*#1) .. (\expfw,0)--cycle;
    \foreach \i in {1,...,9}{\draw[#2,line width=.4pt] (0,{-#1*\i/10}) -- ++(\expfw,{.04+.045*#1*\i});}
  \end{scope}
  \draw[#2,line width=.8pt,line join=round] (0,0)--(0,-#1) .. controls (.5*\expfw,-.55*#1) and (.95*\expfw,-.28*#1) .. (\expfw,0);
  \fill[#2] (-.012,-.005) rectangle (\expfw+.012,.095);
  \fill[white] (.055,.045) circle[radius=.017] (\expfw-.055,.045) circle[radius=.017];}

\ifarxiv\else
  \addtocounter{figure}{1}
\def\rw{1.434}
\def\rh{.952}
\newcommand{\rolltile}[3]{%
  \node[explabel,anchor=base west,inner sep=0pt] at (#1,\rh+.09) {#3};
  \foreach \k in {1,...,#2}{
    \fill[expwash,rounded corners=1pt] ({#1+(\rw+.06)*(\k-1)},0) rectangle ++(\rw,\rh);
    \draw[expgrid,line width=.3pt] ({#1+(\rw+.06)*(\k-1)+.06},.06)--++(\rw-.12,\rh-.12) ({#1+(\rw+.06)*(\k-1)+.06},\rh-.06)--++(\rw-.12,-\rh+.12);}}
\newcommand{\rollframes}[3]{%
  \foreach \k in {1,...,#2}{
    \node[inner sep=0pt,anchor=south west] at ({#1+(\rw+.06)*(\k-1)},0) {\includegraphics[width=\rw cm,height=\rh cm]{figure/rollouts/#3_\k.jpg}};}}
\newcommand{\rollgroup}[3]{%
  \node[explabel,anchor=base west,inner sep=0pt] at (#1,\rh+.48) {\textbf{#3}};
  \draw[expax,line width=.4pt] (#1,\rh+.40)--(#2,\rh+.40);}
\begin{figure*}[t]
\centering
\begin{tikzpicture}[expplot]
  \rollgroup{0}{5.916}{TidyBot++ Kinova}       \rolltile{0}{4}{Pick-place} \rollframes{0}{4}{kinova}
  \rollgroup{6.096}{12.012}{TidyBot++ xArm7}   \rolltile{6.096}{4}{Whole-arm drawer closing} \rollframes{6.096}{4}{xarm}
  \rollgroup{12.192}{18.108}{YAM}              \rolltile{12.192}{4}{Pick-place} \rollframes{12.192}{4}{yam}
\end{tikzpicture}
\caption{\textbf{Real-world deployment of \method{}.} \method{} enables robust manipulation across diverse physical platforms without being trained on these robots.}
\label{fig:exp-rollouts}
\end{figure*}
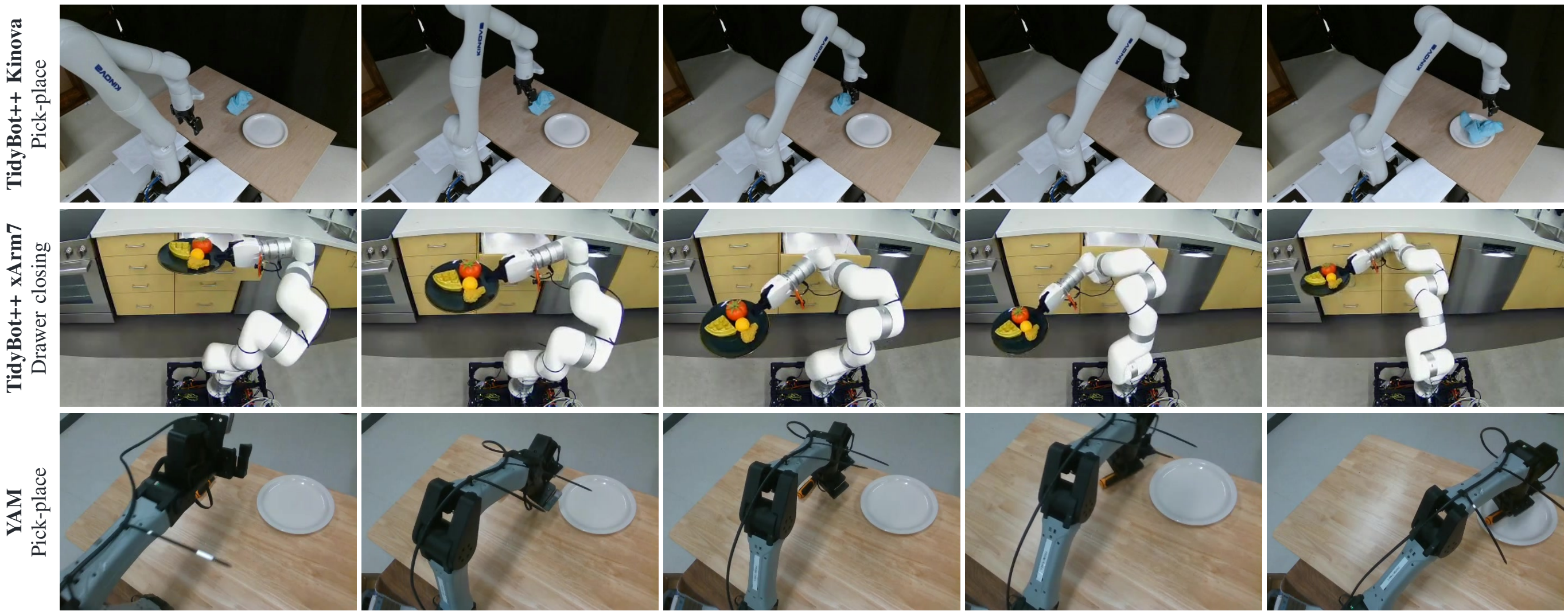

  \addtocounter{figure}{-2}
\fi

\subsection{Embodiment-Conditioned Policy}
\label{sec:policy}

A policy that controls diverse robot embodiments needs to ground its actions in each robot’s physical characteristics. To this end, we extend \piofive{}~\cite{black2025pi05} to condition on an encoding $e$ of the robot’s embodiment. Given camera images $o_t$, a language instruction $\ell$, the robot state $q_t$, and the embodiment encoding $e$, the policy models the distribution $\pi_\theta(A_t \mid o_t,\ell,q_t,e)$ over a chunk $A_t$ of $H$ future actions (\figref{fig:method}b).

\para{Embodiment encoding}
The embodiment encoding $e$ contains one vector per control dimension. Each vector holds the joint's position, axis, and limits, the mass and inertia it drives, and its friction, torque limits, and servo gains. A final vector holds robot-level properties, namely total mass, overall dimensions, control frequency, and the gripper's aperture range. We append $e$ to the image and language tokens in the input prefix of the \piofive{} backbone.

\para{Action space}
The policy outputs joint-position commands, 
which avoids assumptions about inverse kinematics or the task. 
To remove arbitrary conventions across robots, we express joint positions $\phi$ in a canonical robot-model frame and predict chunk targets relative to the current joint state $\phi_t$ over horizon $H$ to limit error accumulation. Unlike prior work that computes per-robot normalization statistics~\cite{kim2024openvla, physicalintelligence2026pi07}, we compute statistics globally so per-robot scaling does not preclude zero-shot transfer. The policy also outputs normalized gripper closedness and, for mobile robots, planar base velocities.

\subsection{Data Collection and Training}
\label{sec:training}

\para{Data collection}
We sample robots from the embodiment distribution and retain only those for which the task is feasible and the object of interest is visible to the robot’s camera.
For each retained robot, a motion planner solves the task, and the robot's own controller executes the plan at its sampled control rate. The resulting dataset $\mathcal{D}_{\mathrm{sim}}$ contains demonstrations from a large number of distinct embodiments, each paired with the encoding of the robot that produced it.

\para{Training}
We co-train the policy on $\mathcal{D}=\mathcal{D}_{\mathrm{sim}}\cup\mathcal{D}_{\mathrm{real}}$ by flow matching, where $\mathcal{D}_{\mathrm{real}}$ denotes real-robot datasets. For a normalized action chunk $A$ with policy inputs $c_t$, Gaussian noise $\epsilon$ and flow time $u\in[0,1]$, we form $A_u=(1-u)A+u\epsilon$ and minimize $\mathcal{L}(\theta)=\mathbb{E}_{(c_t,A)\sim\mathcal{D},\,u,\,\epsilon}\!\left[\left\|v_\theta(A_u,u,c_t)-(\epsilon-A)\right\|_{W}^{2}\right],$
where the expectation runs over data from all generated and real robots, $c_t$ includes the embodiment token of the robot that produced the demonstration, and the action mask $W$ restricts the error to the action dimensions present on that robot. 

\ifarxiv
\section{Experiments}
\label{sec:experiments}
\ifshort\else
\begin{figure}[t]
\centering
\begin{tikzpicture}[expplot]
  \def\px#1{1.95+(#1-5)*.0478}
  \begin{scope}[shift={(.10,2.92)}]
    \node[draw=white,line width=.4pt,fill=tTest,circle,inner sep=0pt,minimum size=4.6pt] at (0,0) {};
    \node[draw=white,line width=.4pt,fill=tTest,rectangle,inner sep=0pt,minimum size=4.2pt] at (1.72,0) {};
    \node[draw=white,line width=.4pt,fill=tTest,diamond,inner sep=0pt,minimum size=5.4pt] at (2.92,0) {};
    \node[draw=white,line width=.4pt,fill=tTest,regular polygon,regular polygon sides=3,inner sep=0pt,minimum size=5.6pt] at (4.10,-.01) {};
    \foreach \xx/\nm in {0/Kinova Gen3, 1.72/xArm7, 2.92/Franka, 4.10/YAM}{\node[explabel,anchor=west] at (\xx+.10,0) {\nm};}
    \fill[expoursC] (5.05,-.07) rectangle (5.27,.07); \node[explabel,anchor=west] at (5.30,0) {5--95\%};
    \fill[expoursB] (6.25,-.07) rectangle (6.47,.07); \node[explabel,anchor=west] at (6.50,0) {25--75\%};
  \end{scope}
  \node[explabel,anchor=base east] at (1.80,2.52) {$P_5$};
  \node[explabel,anchor=base west] at (6.40,2.52) {$P_{95}$};
  \foreach \r/\lab/\lo/\hi/\pg/\pxa/\pf/\py in {
      6/{Reach (m)}/0.30/1.5/69.7/54.7/64.6/35.8,
      5/{Link radius ratio}/0.040/0.11/15.0/65.5/52.5/77.1,
      4/{Density (kg/m$^3$)}/88/{1,800}/20.5/6.5/57.3/27.8,
      3/{Torque margin}/0.83/6.6/15.1/80.4/29.5/29.5,
      2/{Joint speed (rad/s)}/0.90/10/11.8/52.1/40.4/80.9,
      1/{Servo bandwidth (rad/s)}/2.1/93/7.7/43.0/59.9/59.5,
      0/{Damping ratio}/0.15/4.9/91.0/78.5/46.8/20.2}{
    \begin{scope}[shift={(0,.34*\r+.20)}]
      \fill[expoursC] ({\px{5}},-.11) rectangle ({\px{95}},.11);
      \fill[expoursB] ({\px{25}},-.11) rectangle ({\px{75}},.11);
      \draw[expoursA,line width=.9pt] ({\px{50}},-.13)--({\px{50}},.13);
      \node[explabel,anchor=east] at (1.80,0) {\lab\quad\lo};
      \node[explabel,anchor=west] at (6.40,0) {\hi};
      \node[draw=white,line width=.4pt,fill=tTest,circle,inner sep=0pt,minimum size=4.6pt] at ({\px{\pg}},0) {};
      \node[draw=white,line width=.4pt,fill=tTest,rectangle,inner sep=0pt,minimum size=4.2pt] at ({\px{\pxa}},0) {};
      \node[draw=white,line width=.4pt,fill=tTest,diamond,inner sep=0pt,minimum size=5.4pt] at ({\px{\pf}},0) {};
      \node[draw=white,line width=.4pt,fill=tTest,regular polygon,regular polygon sides=3,inner sep=0pt,minimum size=5.6pt] at ({\px{\py}},0) {};
    \end{scope}}
  \draw[expax] ({\px{5}},0)--({\px{95}},0);
  \foreach \p in {5,25,50,75,95}{\draw[expax] ({\px{\p}},0)--({\px{\p}},-.06); \node[explabel,anchor=north] at ({\px{\p}},-.09) {\p};}
  \node[explabel,anchor=north] at ({\px{50}},-.36) {Percentile within the embodiment distribution};
\end{tikzpicture}
\caption{\textbf{Test platforms within the embodiment distribution.} Each row is one design variable, with the 5th and 95th percentiles of the distribution given at the sides and its median marked by a line. The four real platforms fall inside the distribution on every variable, and near its edge on some.}
\label{fig:exp-percentiles}
\end{figure}\fi

Our experiments address three questions.
\begin{enumerate}
    \item[\qone.] Can our generalist policy \method{} transfer zero-shot to diverse unseen embodiments in the real world?
    \item[\qtwo.] How important is embodiment conditioning for learning and transfer across embodiments?
    \item[\qthree.] How does model performance scale with the number of training embodiments?
\end{enumerate}
We answer \qone{} with the policy trained on the full mixture of simulated and real data. Since each answer to \qtwo{} and \qthree{} requires training several policies, we study these two questions at a smaller scale in simulation.

\def\exprealn{25}
\begin{figure}[t]
\centering
\begin{tikzpicture}[expplot]
  \colorlet{expbaseLAP}{expbaseA!62!expbaseC}\colorlet{expbaseOmni}{expbaseA!28!expbaseC}
  \foreach \xx/\c/\nm in {.55/expoursA/{\method{}}, 2.15/expbaseA/{RAX}, 3.55/expbaseLAP/{LAP}, 4.90/expbaseOmni/{OmniAct}, 6.70/expbaseC/{$\pi_{0.5}$}}{
    \begin{scope}[shift={(\xx,2.80)}]\expswatch{\c}{\nm}\end{scope}}
  \expyaxis \expxaxis{7.95}
  \foreach \xx/\va/\vb/\vc/\vd/\ve/\lab in {
      1.40/68/20/12/0/0/{Pick-place}, 3.975/74/0/0/0/0/{Whole-arm drawer closing}, 6.55/72/64/16/10/0/{Pick-place}}{
    \foreach \k/\v/\c in {0/\va/expoursA, 1/\vb/expbaseA, 2/\vc/expbaseLAP, 3/\vd/expbaseOmni, 4/\ve/expbaseC}{
      \ifnum\v<0 \node[font=\figfont\tiny,inner sep=.5pt,anchor=west,rotate=90,text=expink!70] at ({\xx-.81+.41*\k},.04) {not run yet};\else
      \fill[\c] ({\xx-1.015+.41*\k},0) rectangle ({\xx-1.015+.41*\k+.39},{\v*\expy});
      \node[explabel,inner sep=.6pt,anchor=south] at ({\xx-.82+.41*\k},{\v*\expy+.01}) {\v};\fi}
    \node[explabel,anchor=north,align=center] at (\xx,-.08) {\lab};}
  \begin{scope}[shift={(1.40,-1.32)},scale=.42]\expBase\end{scope}
  \begin{scope}[shift={(1.40,-1.13)},scale=.50]\expKinova\end{scope}
  \begin{scope}[shift={(3.975,-1.32)},scale=.42]\expBase\end{scope}
  \begin{scope}[shift={(3.975,-1.13)},scale=.50]\expXarm\end{scope}
  \begin{scope}[shift={(6.55,-1.28)},scale=.72]\expYam\end{scope}
  \foreach \xx/\nm in {1.40/{TidyBot++ Kinova}, 3.975/{TidyBot++ xArm7}, 6.55/{YAM}}{
    \node[font=\figfont\tiny,inner sep=1pt,text=expink,anchor=north,align=center] at (\xx,-1.30) {\nm};}
\end{tikzpicture}
\caption{\textbf{Real-world transfer.} \method{} substantially outperforms baselines on unseen real-world embodiments.}
\label{fig:exp-real}
\end{figure}
\input{figure/rollouts-arxiv}
\subsection{Real-World Transfer}
\label{sec:exp-real}

\para{Setup}
We study two tasks: pick-and-place and whole-arm drawer closing. We sample about 86,000 embodiments from the full embodiment distribution (\secref{sec:emb-generation}). We collect 1.4M demonstrations on these embodiments across two kinds of environments: real-to-sim reconstruction of our lab spaces and household scenes of MolmoBot~\cite{deshpande2026molmob0t}.
We train \method{} pre-trained from \piofive{} on this data, 0.55M simulated trajectories from MolmoBot~\cite{deshpande2026molmob0t}, and 79K episodes from DROID~\cite{khazatsky2024droid} for 320K gradient steps with a batch size of 2,048.



\para{Hardware setup}
We deploy the policy on three physical platforms, all unseen during training:
a TidyBot++ mobile base~\cite{wu2024tidybot} fitted with a Kinova Gen3, the same base fitted with a UFactory xArm7, and a YAM mounted on a stationary base.

\para{Baselines}
We compare \method{} to four representative baselines. RAX~\cite{huang2026rax} is an agentic method in which a coding agent writes control programs through online exploration. To match our evaluation setting, RAX explores only on the generated embodiments in simulation, and we deploy the resulting programs on the real-world test platforms zero-shot. LAP~\cite{zha2026lap} is a cross-embodiment VLA designed for zero-shot transfer to unseen robots via language actions. OmniAct~\cite{fan2026omniact} is a concurrent policy trained in simulation on procedurally generated arms and conditioned on each robot's kinematic graph in the camera frames. We run its released checkpoint and calibrate the camera extrinsics it requires on every platform, although \method{} does not use them. Finally, \piofive{}~\cite{black2025pi05} is a generalist VLA trained on large-scale real-robot data.

\para{Results}
\figref{fig:exp-real} reports real-world zero-shot success rates across three unseen platforms. Overall, \method{} outperforms every baseline on every task. These results show that scaling embodiment-conditioned policies in simulation enables reliable zero-shot transfer to novel real-world robots. In contrast, \piofive{} scores 0\% on all three evaluations, and LAP reaches only 12\% on Kinova, 16\% on YAM, and 0\% on xArm7. Trained on a narrow set of real-robot morphologies, \piofive{} outputs actions that fail to generalize to unseen kinematics and low-level controllers. OmniAct exhibits similar transfer limitations, scoring 0\% on Kinova and xArm7 and 10\% on YAM. Its pick-and-place execution suffers from poor grasp control, failing to reach a valid grasp pose or close the gripper on Kinova while frequently dropping objects due to premature release on YAM. During xArm7 drawer closing, it either tilts the plate until objects fall off or pushes the drawer with excessive force, inducing system instability. 

RAX succeeds only on pick-and-place tasks. On Kinova, its perception pipeline suffers from depth estimation errors, premature gripper closure before reaching a valid grasp pose, and perception failures when the arm occludes the target object. On xArm7, RAX fails structurally because an end-effector trajectory representation cannot express the whole-arm coordination required to push the drawer with the elbow while balancing the plate. 
\method{} overcomes both failure modes: it sustains accurate manipulation under arm occlusion on Kinova, coordinates elbow pushing with plate stabilization on xArm7, and reaches 72\% on YAM despite the platform's short reach and high tracking error (\figref{fig:exp-rollouts}).

\subsection{Embodiment Conditioning}
\label{sec:exp-conditioning}

\para{Setup}
We study drawer opening and pick-and-place using smaller datasets collected with the procedure in \secref{sec:exp-real}, but over narrower embodiment distributions. For drawer opening, we vary joint layout, size, dynamics, and controller gains across 1,581 embodiments. For pick-and-place, we randomize only the control frequency from 5 to 50\,Hz. On each dataset, we train \method{} and an unconditioned policy (\piofive{}), and evaluate both on seen and unseen embodiments.

\def\cby{.0225}
\newcommand{\cbaraxis}[1]{%
  \draw[expax] (0,0)--(0,{80*\cby});
  \foreach \v in {20,40,60,80,100}{
    \draw[expax] (0,{(\v-20)*\cby})--(-.06,{(\v-20)*\cby});
    \node[explabel,anchor=east] at (-.09,{(\v-20)*\cby}) {\v};}
  \ifnum#1=1 \node[explabel,rotate=90,anchor=south] at (-.50,{40*\cby}) {Success rate (\%)};\fi
  \draw[expax] (0,0)--(3.20,0);}
\newcommand{\cbar}[3]{%
  \fill[#3] ({#1},0) rectangle ({#1+.42},{(#2-20)*\cby});
  \node[explabel,anchor=south] at ({#1+.21},{(#2-20)*\cby+.02}) {#2};}
\begin{figure}[t]
\centering
\begin{tikzpicture}[expplot]
  \begin{scope}
    \begin{scope}[shift={(1.30,2.08)}]\expswatch{expoursA}{\method{}}\end{scope}
    \begin{scope}[shift={(2.75,2.08)}]\expswatch{expbaseA}{No conditioning}\end{scope}
    \cbaraxis{1}
    \node[explabel,anchor=north] at (1.60,-.36) {Embodiments};
    \node[explabel,anchor=north] at (1.60,-.70) {(a) Open drawer};
    \foreach \gx/\a/\b/\lab in {.85/79/81/{Seen}, 2.35/46/61/{Unseen}}{
      \cbar{\gx-.45}{\b}{expoursA} \cbar{\gx+.03}{\a}{expbaseA}
      \node[explabel,anchor=north,align=center] at (\gx,-.08) {\lab};}
    \begin{scope}[shift={(4.42,0)}]
      \node[explabel,anchor=north] at (1.60,-.36) {Embodiments};
      \node[explabel,anchor=north] at (1.60,-.70) {(b) Pick-and-place};
      \cbaraxis{0}
      \cbar{.40}{78}{expoursA} \cbar{.88}{44}{expbaseA}
      \cbar{1.90}{77}{expoursA}
      \cbar{2.38}{38}{expbaseA}
      \foreach \gx/\lab in {.85/{Seen}, 2.35/{Unseen}}{
        \node[explabel,anchor=north,align=center] at (\gx,-.08) {\lab};}
    \end{scope}
  \end{scope}
\end{tikzpicture}
\caption{\textbf{Effect of embodiment conditioning.} \method{} outperforms the unconditioned baseline (\piofive{}) on seen and unseen embodiments on two tasks.}
\label{fig:exp-controlled}
\end{figure}
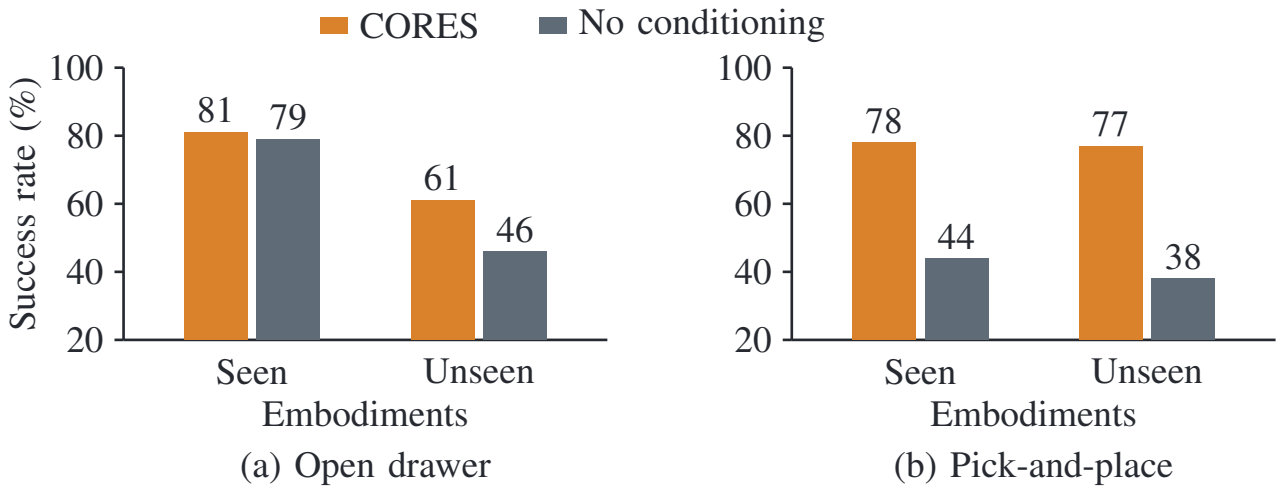

\input{figure/conditioning-rollouts-arxiv}
\newcommand{\cmark}[3]{\fill[#3] (#1,{#2*\expy}) circle[radius=1.6pt];}
\begin{figure}[t]
\centering
\def\expy{.018}
\begin{tikzpicture}[expplot]
  \begin{scope}[shift={(.60,2.08)}]
    \draw[expoursA,line width=1pt] (0,0)--(.36,0); \fill[expoursA] (.18,0) circle[radius=1.6pt];
    \node[explabel,anchor=west] at (.40,0) {Seen embodiments};
    \draw[expoursA,line width=1pt,densely dashed] (2.50,0)--(2.86,0); \fill[expoursA] (2.68,0) circle[radius=1.6pt];
    \node[explabel,anchor=west] at (2.90,0) {Unseen embodiments};
  \end{scope}
  \expyaxis \expxaxis{3.30}
  \foreach \xx/\lab in {.30/49,.84/99,1.38/198,1.92/395,2.46/790,3.00/{1,581}}{
    \draw[expax] (\xx,0)--(\xx,-.06); \node[explabel,anchor=north] at (\xx,-.09) {\lab};}
  \node[explabel,anchor=north] at (1.65,-.36) {Training embodiments};
  \node[explabel,anchor=north] at (1.65,-.70) {(a) Open drawer};
  \begin{scope}[y=\expy cm]
    \draw[expoursA,line width=1pt] plot coordinates {(.30,55)(.84,63)(1.38,70)(1.92,70)(2.46,77)(3.00,82)};
    \draw[expoursA,line width=1pt,densely dashed] plot coordinates {(.30,10)(.84,19)(1.38,32)(1.92,38)(2.46,50)(3.00,61)};
  \end{scope}
  \foreach \xx/\vv in {.30/55,.84/63,1.38/70,1.92/70,2.46/77,3.00/82}{\cmark{\xx}{\vv}{expoursA}}
  \foreach \xx/\vv in {.30/10,.84/19,1.38/32,1.92/38,2.46/50,3.00/61}{\cmark{\xx}{\vv}{expoursA}}
  \begin{scope}[shift={(4.42,0)}]
    \node[explabel,anchor=north] at (1.60,-.36) {Training embodiments};
    \node[explabel,anchor=north] at (1.60,-.70) {(b) Pick-and-place};
    \expyaxis[0] \expxaxis{3.20}
    \foreach \xx/\lab in {.35/1,1.20/2,2.05/4,2.90/8}{
      \draw[expax] (\xx,0)--(\xx,-.06); \node[explabel,anchor=north] at (\xx,-.09) {\lab};}
    \begin{scope}[y=\expy cm]
      \draw[expoursA,line width=1pt] plot coordinates {(.35,13)(1.20,51)(2.05,78)(2.90,86)};
      \draw[expoursA,line width=1pt,densely dashed] plot coordinates {(.35,5)(1.20,34)(2.05,77)(2.90,79)};
    \end{scope}
    \foreach \xx/\vv in {.35/13,1.20/51,2.05/78,2.90/86}{\cmark{\xx}{\vv}{expoursA}}
    \foreach \xx/\vv in {.35/5,1.20/34,2.05/77,2.90/79}{\cmark{\xx}{\vv}{expoursA}}
  \end{scope}
\end{tikzpicture}
\caption{\textbf{Scaling the number of embodiments.} Success of \method{} on seen and unseen embodiments against the number of training embodiments.
}
\label{fig:exp-scaling}
\end{figure}
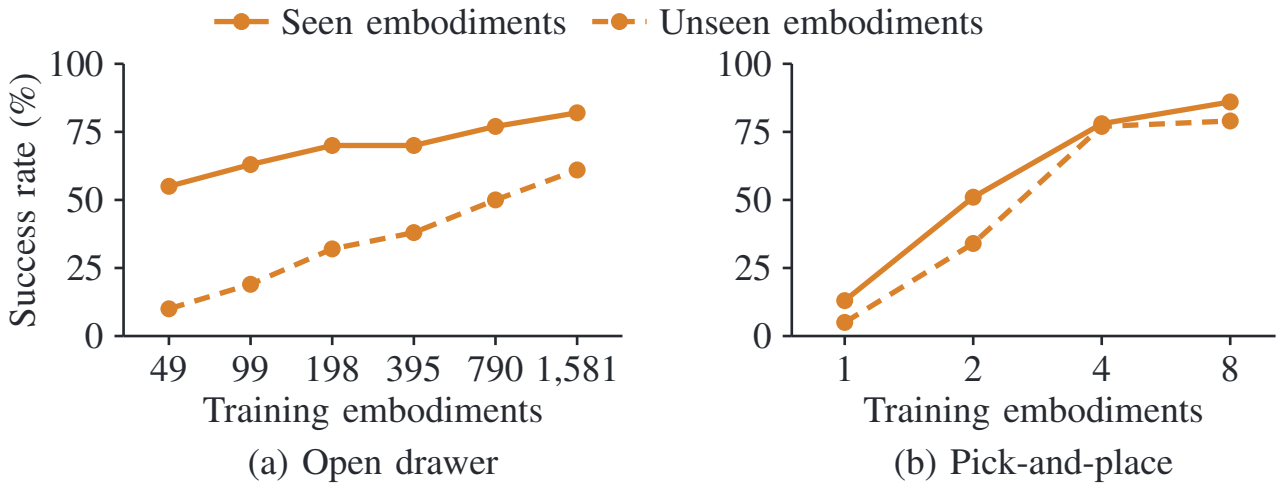

\para{Results}
On drawer opening (\figref{fig:exp-controlled}a), both policies achieve high success on seen embodiments (81\% vs.\ 79\%). On unseen embodiments, however, the unconditioned policy drops sharply to 46\%, whereas \method{} reaches 61\%. This contrast suggests that without explicit conditioning, the policy overfits to visual and proprioceptive cues that distinguish training robots but fail to generalize to novel morphologies. Conditioning on the embodiment token removes this ambiguity by grounding action prediction directly in physical parameters.
The gap widens further when embodiment properties are completely unobservable from raw inputs (\figref{fig:exp-controlled}b). Across control rates from 5 to 50\,Hz, identical observations require predicting action chunks at different temporal strides. With explicit conditioning, \method{} achieves substantially higher success on seen rates and shows almost no degradation on novel control frequencies. This robustness highlights the practical value of embodiment conditioning for real-world deployment, where control rates vary across platforms.

\figref{fig:exp-cond-rollouts} shows qualitative rollouts of both policies. On drawer opening, the unconditioned policy suffers from tracking errors and fails to make accurate contact with the handle. On pick-and-place, it executes mistimed motions that miss the target object, whereas \method{} completes both tasks cleanly.

\subsection{Scaling Embodiments}
\label{sec:exp-scaling}

\para{Setup}
Using the tasks and datasets from \secref{sec:exp-conditioning}, we train \method{} on nested subsets of training embodiments. We evaluate all policies on a fixed set of unseen embodiments and on the seen embodiments shared across all subsets.


\para{Results}
Scaling the number of training embodiments consistently improves transfer to unseen robots while also boosting performance on seen ones (\figref{fig:exp-scaling}). On drawer opening, unseen success rises monotonically with every doubling of embodiments, from 10\% at 49 embodiments to 61\% at 1,581, with no sign of saturation. Seen performance also climbs from 55\% to 82\%, indicating that additional embodiments contribute broader environment and state-action diversity that yields positive transfer across training robots. At the same time, the generalization gap narrows from 45 to 21 percentage points. 
On pick-and-place, success on both seen and unseen control frequencies also improves, and the gap between them is much smaller than on drawer opening.
Together, these results confirm that scaling embodiments in simulation systematically drives zero-shot transfer while benefiting seen platforms.

\else
  \section{Experiments}
\label{sec:experiments}
\ifshort\else
\begin{figure}[t]
\centering
\begin{tikzpicture}[expplot]
  \def\px#1{1.95+(#1-5)*.0478}
  \begin{scope}[shift={(.10,2.92)}]
    \node[draw=white,line width=.4pt,fill=tTest,circle,inner sep=0pt,minimum size=4.6pt] at (0,0) {};
    \node[draw=white,line width=.4pt,fill=tTest,rectangle,inner sep=0pt,minimum size=4.2pt] at (1.72,0) {};
    \node[draw=white,line width=.4pt,fill=tTest,diamond,inner sep=0pt,minimum size=5.4pt] at (2.92,0) {};
    \node[draw=white,line width=.4pt,fill=tTest,regular polygon,regular polygon sides=3,inner sep=0pt,minimum size=5.6pt] at (4.10,-.01) {};
    \foreach \xx/\nm in {0/Kinova Gen3, 1.72/xArm7, 2.92/Franka, 4.10/YAM}{\node[explabel,anchor=west] at (\xx+.10,0) {\nm};}
    \fill[expoursC] (5.05,-.07) rectangle (5.27,.07); \node[explabel,anchor=west] at (5.30,0) {5--95\%};
    \fill[expoursB] (6.25,-.07) rectangle (6.47,.07); \node[explabel,anchor=west] at (6.50,0) {25--75\%};
  \end{scope}
  \node[explabel,anchor=base east] at (1.80,2.52) {$P_5$};
  \node[explabel,anchor=base west] at (6.40,2.52) {$P_{95}$};
  \foreach \r/\lab/\lo/\hi/\pg/\pxa/\pf/\py in {
      6/{Reach (m)}/0.30/1.5/69.7/54.7/64.6/35.8,
      5/{Link radius ratio}/0.040/0.11/15.0/65.5/52.5/77.1,
      4/{Density (kg/m$^3$)}/88/{1,800}/20.5/6.5/57.3/27.8,
      3/{Torque margin}/0.83/6.6/15.1/80.4/29.5/29.5,
      2/{Joint speed (rad/s)}/0.90/10/11.8/52.1/40.4/80.9,
      1/{Servo bandwidth (rad/s)}/2.1/93/7.7/43.0/59.9/59.5,
      0/{Damping ratio}/0.15/4.9/91.0/78.5/46.8/20.2}{
    \begin{scope}[shift={(0,.34*\r+.20)}]
      \fill[expoursC] ({\px{5}},-.11) rectangle ({\px{95}},.11);
      \fill[expoursB] ({\px{25}},-.11) rectangle ({\px{75}},.11);
      \draw[expoursA,line width=.9pt] ({\px{50}},-.13)--({\px{50}},.13);
      \node[explabel,anchor=east] at (1.80,0) {\lab\quad\lo};
      \node[explabel,anchor=west] at (6.40,0) {\hi};
      \node[draw=white,line width=.4pt,fill=tTest,circle,inner sep=0pt,minimum size=4.6pt] at ({\px{\pg}},0) {};
      \node[draw=white,line width=.4pt,fill=tTest,rectangle,inner sep=0pt,minimum size=4.2pt] at ({\px{\pxa}},0) {};
      \node[draw=white,line width=.4pt,fill=tTest,diamond,inner sep=0pt,minimum size=5.4pt] at ({\px{\pf}},0) {};
      \node[draw=white,line width=.4pt,fill=tTest,regular polygon,regular polygon sides=3,inner sep=0pt,minimum size=5.6pt] at ({\px{\py}},0) {};
    \end{scope}}
  \draw[expax] ({\px{5}},0)--({\px{95}},0);
  \foreach \p in {5,25,50,75,95}{\draw[expax] ({\px{\p}},0)--({\px{\p}},-.06); \node[explabel,anchor=north] at ({\px{\p}},-.09) {\p};}
  \node[explabel,anchor=north] at ({\px{50}},-.36) {Percentile within the embodiment distribution};
\end{tikzpicture}
\caption{\textbf{Test platforms within the embodiment distribution.} Each row is one design variable, with the 5th and 95th percentiles of the distribution given at the sides and its median marked by a line. The four real platforms fall inside the distribution on every variable, and near its edge on some.}
\label{fig:exp-percentiles}
\end{figure}\fi

Our experiments address three questions.
\begin{enumerate}
    \item[\qone.] Can our generalist policy \method{} transfer zero-shot to diverse unseen embodiments in the real world?
    \item[\qtwo.] How important is embodiment conditioning for learning and transfer across embodiments?
    \item[\qthree.] How does model performance scale with the number of training embodiments?
\end{enumerate}
We answer \qone{} with the policy trained on the full mixture of simulated and real data. Since each answer to \qtwo{} and \qthree{} requires training several policies, we study these two questions at a smaller scale in simulation.

\subsection{Real-World Transfer}
\label{sec:exp-real}

\para{Setup}
We study two tasks: pick-and-place and whole-arm drawer closing. We sample about 86,000 embodiments from the full embodiment distribution (\secref{sec:emb-generation}). We collect 1.4M demonstrations on these embodiments across two kinds of environments: real-to-sim reconstruction of our lab spaces and household scenes of MolmoBot~\cite{deshpande2026molmob0t}.
We train \method{} pre-trained from \piofive{} on this data, 0.55M simulated trajectories from MolmoBot~\cite{deshpande2026molmob0t}, and 79K episodes from DROID~\cite{khazatsky2024droid} for 320K gradient steps with a batch size of 2,048.



\para{Hardware setup}
We deploy the policy on three physical platforms, all unseen during training:
a TidyBot++ mobile base~\cite{wu2024tidybot} fitted with a Kinova Gen3, the same base fitted with a UFactory xArm7, and a YAM mounted on a stationary base.

\def\exprealn{25}
\begin{figure}[t]
\centering
\begin{tikzpicture}[expplot]
  \colorlet{expbaseLAP}{expbaseA!62!expbaseC}\colorlet{expbaseOmni}{expbaseA!28!expbaseC}
  \foreach \xx/\c/\nm in {.55/expoursA/{\method{}}, 2.15/expbaseA/{RAX}, 3.55/expbaseLAP/{LAP}, 4.90/expbaseOmni/{OmniAct}, 6.70/expbaseC/{$\pi_{0.5}$}}{
    \begin{scope}[shift={(\xx,2.80)}]\expswatch{\c}{\nm}\end{scope}}
  \expyaxis \expxaxis{7.95}
  \foreach \xx/\va/\vb/\vc/\vd/\ve/\lab in {
      1.40/68/20/12/0/0/{Pick-place}, 3.975/74/0/0/0/0/{Whole-arm drawer closing}, 6.55/72/64/16/10/0/{Pick-place}}{
    \foreach \k/\v/\c in {0/\va/expoursA, 1/\vb/expbaseA, 2/\vc/expbaseLAP, 3/\vd/expbaseOmni, 4/\ve/expbaseC}{
      \ifnum\v<0 \node[font=\figfont\tiny,inner sep=.5pt,anchor=west,rotate=90,text=expink!70] at ({\xx-.81+.41*\k},.04) {not run yet};\else
      \fill[\c] ({\xx-1.015+.41*\k},0) rectangle ({\xx-1.015+.41*\k+.39},{\v*\expy});
      \node[explabel,inner sep=.6pt,anchor=south] at ({\xx-.82+.41*\k},{\v*\expy+.01}) {\v};\fi}
    \node[explabel,anchor=north,align=center] at (\xx,-.08) {\lab};}
  \begin{scope}[shift={(1.40,-1.32)},scale=.42]\expBase\end{scope}
  \begin{scope}[shift={(1.40,-1.13)},scale=.50]\expKinova\end{scope}
  \begin{scope}[shift={(3.975,-1.32)},scale=.42]\expBase\end{scope}
  \begin{scope}[shift={(3.975,-1.13)},scale=.50]\expXarm\end{scope}
  \begin{scope}[shift={(6.55,-1.28)},scale=.72]\expYam\end{scope}
  \foreach \xx/\nm in {1.40/{TidyBot++ Kinova}, 3.975/{TidyBot++ xArm7}, 6.55/{YAM}}{
    \node[font=\figfont\tiny,inner sep=1pt,text=expink,anchor=north,align=center] at (\xx,-1.30) {\nm};}
\end{tikzpicture}
\caption{\textbf{Real-world transfer.} \method{} substantially outperforms baselines on unseen real-world embodiments.}
\label{fig:exp-real}
\end{figure}
\addtocounter{figure}{1}

\para{Baselines}
We compare \method{} to four representative baselines. RAX~\cite{huang2026rax} is an agentic method in which a coding agent writes control programs through online exploration. To match our evaluation setting, RAX explores only on the generated embodiments in simulation, and we deploy the resulting programs on the real-world test platforms zero-shot. LAP~\cite{zha2026lap} is a cross-embodiment VLA designed for zero-shot transfer to unseen robots via language actions. OmniAct~\cite{fan2026omniact} is a concurrent policy trained in simulation on procedurally generated arms and conditioned on each robot's kinematic graph in the camera frames. We run its released checkpoint and calibrate the camera extrinsics it requires on every platform, although \method{} does not use them. Finally, \piofive{}~\cite{black2025pi05} is a generalist VLA trained on large-scale real-robot data.

\para{Results}
\figref{fig:exp-real} reports real-world zero-shot success rates across three unseen platforms. Overall, \method{} outperforms every baseline on every task. These results show that scaling embodiment-conditioned policies in simulation enables reliable zero-shot transfer to novel real-world robots. In contrast, \piofive{} scores 0\% on all three evaluations, and LAP reaches only 12\% on Kinova, 16\% on YAM, and 0\% on xArm7. Trained on a narrow set of real-robot morphologies, \piofive{} outputs actions that fail to generalize to unseen kinematics and low-level controllers. OmniAct exhibits similar transfer limitations, scoring 0\% on Kinova and xArm7 and 10\% on YAM. Its pick-and-place execution suffers from poor grasp control, failing to reach a valid grasp pose or close the gripper on Kinova while frequently dropping objects due to premature release on YAM. During xArm7 drawer closing, it either tilts the plate until objects fall off or pushes the drawer with excessive force, inducing system instability. 

RAX succeeds only on pick-and-place tasks. On Kinova, its perception pipeline suffers from depth estimation errors, premature gripper closure before reaching a valid grasp pose, and perception failures when the arm occludes the target object. On xArm7, RAX fails structurally because an end-effector trajectory representation cannot express the whole-arm coordination required to push the drawer with the elbow while balancing the plate. 
\method{} overcomes both failure modes: it sustains accurate manipulation under arm occlusion on Kinova, coordinates elbow pushing with plate stabilization on xArm7, and reaches 72\% on YAM despite the platform's short reach and high tracking error (\figref{fig:exp-rollouts}).

\begin{figure}[t]
\centering
\begin{tikzpicture}[expplot]
  \node[explabel,anchor=base,text=expoursA] at (2.405,2.50) {\textbf{\method{}}};
  \node[explabel,anchor=base,text=expbaseA] at (6.615,2.50) {\textbf{No conditioning}};
  \foreach \row/\task/\lab in {1/drawer/{Open\\drawer}, 0/pnp/{Pick-and-\\place}}{
    \node[explabel,rotate=90,anchor=south,align=center] at (.32,1.20*\row+.57) {\lab};
    \foreach \col/\pol in {0/ours, 1/none}{
      \foreach \k in {2,3}{
        \node[inner sep=0pt,anchor=south west,draw=expgrid,line width=.3pt] at (.36+4.21*\col+2.07*\k-4.14,1.20*\row) {\includegraphics[width=2.02cm,height=1.136cm]{figure/cond-rollouts/\task_\pol_\k.jpg}};}}}
\end{tikzpicture}
\caption{\textbf{Qualitative comparison.} Without the embodiment token, the policy fails to ground action prediction on the embodiment parameters, causing the robot to touch the drawer handle without grasping and miss the bowl.}
\label{fig:exp-cond-rollouts}
\end{figure}

\subsection{Embodiment Conditioning}
\label{sec:exp-conditioning}

\para{Setup}
We study drawer opening and pick-and-place using smaller datasets collected with the procedure in \secref{sec:exp-real}, but over narrower embodiment distributions. For drawer opening, we vary joint layout, size, dynamics, and controller gains across 1,581 embodiments. For pick-and-place, we randomize only the control frequency from 5 to 50\,Hz. On each dataset, we train \method{} and an unconditioned policy (\piofive{}), and evaluate both on seen and unseen embodiments.

\para{Results}
On drawer opening (\figref{fig:exp-controlled}a), both policies achieve high success on seen embodiments (81\% vs.\ 79\%). On unseen embodiments, however, the unconditioned policy drops sharply to 46\%, whereas \method{} reaches 61\%. This contrast suggests that without explicit conditioning, the policy overfits to visual and proprioceptive cues that distinguish training robots but fail to generalize to novel morphologies. Conditioning on the embodiment token removes this ambiguity by grounding action prediction directly in physical parameters.
The gap widens further when embodiment properties are completely unobservable from raw inputs (\figref{fig:exp-controlled}b). Across control rates from 5 to 50\,Hz, identical observations require predicting action chunks at different temporal strides. With explicit conditioning, \method{} achieves substantially higher success on seen rates and shows almost no degradation on novel control frequencies. This robustness highlights the practical value of embodiment conditioning for real-world deployment, where control rates vary across platforms.

\figref{fig:exp-cond-rollouts} shows qualitative rollouts of both policies. On drawer opening, the unconditioned policy suffers from tracking errors and fails to make accurate contact with the handle. On pick-and-place, it executes mistimed motions that miss the target object, whereas \method{} completes both tasks cleanly.

\subsection{Scaling Embodiments}
\label{sec:exp-scaling}

\para{Setup}
Using the tasks and datasets from \secref{sec:exp-conditioning}, we train \method{} on nested subsets of training embodiments. We evaluate all policies on a fixed set of unseen embodiments and on the seen embodiments shared across all subsets.


\para{Results}
Scaling the number of training embodiments consistently improves transfer to unseen robots while also boosting performance on seen ones (\figref{fig:exp-scaling}). On drawer opening, unseen success rises monotonically with every doubling of embodiments, from 10\% at 49 embodiments to 61\% at 1,581, with no sign of saturation. Seen performance also climbs from 55\% to 82\%, indicating that additional embodiments contribute broader environment and state-action diversity that yields positive transfer across training robots. At the same time, the generalization gap narrows from 45 to 21 percentage points. 
On pick-and-place, success on both seen and unseen control frequencies also improves, and the gap between them is much smaller than on drawer opening.
Together, these results confirm that scaling embodiments in simulation systematically drives zero-shot transfer while benefiting seen platforms.

\fi

\section{Conclusion}
\label{sec:conclusion}

Our results support the hypothesis that scaling embodiment coverage in simulation, combined with explicit embodiment conditioning, enables a single policy to transfer zero-shot across diverse robots. Our model, \method{}, controls robots it has never seen, both in simulation and in the real world, and substantially outperforms existing methods. We hope this insight contributes to the broader goal of building foundation models that can control any robot.

\bibliographystyle{plainnat}
\ifshort
  \bibliography{references_shortened}
\fi
\end{document}